\documentclass{article}

\usepackage{microtype}
\usepackage{graphicx}
\usepackage{array}
\usepackage{booktabs}
\usepackage{multirow}
\usepackage{flushend}
\usepackage{xcolor}
\usepackage[hyperfootnotes=false]{hyperref}

\usepackage[preprint]{icml2027}
\hypersetup{pdfsubject={Preprint}}

\usepackage{amsmath}
\usepackage{amssymb}
\usepackage{mathtools}
\usepackage{amsthm}

\usepackage[capitalize,noabbrev]{cleveref}

\theoremstyle{plain}
\newtheorem{theorem}{Theorem}[section]
\newtheorem{proposition}[theorem]{Proposition}

\theoremstyle{definition}

\theoremstyle{remark}

\AddToHook{env/proposition/begin}{\crefalias{theorem}{proposition}}
\AddToHook{env/lemma/begin}{\crefalias{theorem}{lemma}}
\AddToHook{env/corollary/begin}{\crefalias{theorem}{corollary}}
\AddToHook{env/definition/begin}{\crefalias{theorem}{definition}}
\AddToHook{env/assumption/begin}{\crefalias{theorem}{assumption}}
\AddToHook{env/remark/begin}{\crefalias{theorem}{remark}}

\newcommand{\papertablestyle}[1][6pt]{%
  \small
  \setlength{\tabcolsep}{#1}%
  \renewcommand{\arraystretch}{1.15}%
}

\icmltitlerunning{Forecast: Today's Query Is Tomorrow's Key}

\begin{document}
\frenchspacing

\twocolumn[
  \icmltitle{Forecast: Today's Query Is Tomorrow's Key}
  \icmlsetsymbol{corres}{$\dagger$}

  \begin{icmlauthorlist}
    \icmlauthor{Choo Sin Wai}{tsinghua,xpeng}
    \icmlauthor{Dake Zhong}{tsinghua,xpeng}
    \icmlauthor{Jingye Zhang}{tsinghua}
    \icmlauthor{Zirong Ding}{tsinghua}
    \icmlauthor{Kangjie Chen}{xpeng}
    \icmlauthor{Dongbin Zhang}{xpeng}
    \icmlauthor{Zhifang Liu}{tsinghua}
    \icmlauthor{Yu Zhang}{xpeng}
    \icmlauthor{Boyang Wang}{corres,xpeng}
    \icmlauthor{Haoqian Wang}{corres,tsinghua}
  \end{icmlauthorlist}

  \icmlaffiliation{tsinghua}{Tsinghua University}
  \icmlaffiliation{xpeng}{XPeng Motors}
  \icmlcorrespondingauthor{Boyang Wang}{wangby7@xiaopeng.com}
  \icmlcorrespondingauthor{Haoqian Wang}{wanghaoqian@tsinghua.edu.cn}
  \icmlkeywords{sequence modeling, recurrent memory, delta rule, language modeling}
  \vskip 0.3in
]

\printAffiliationsAndNotice{}

\begin{abstract}
Delta-rule recurrent language models update a fixed-size memory matrix using the residual between a target and the value retrieved at a write key.
Because the arriving token participates in constructing that key, the update residual can vanish even when the preceding query failed to predict the incoming observation, decoupling memory updates from actual prediction errors.
Inspired by \emph{innovations} in classical recursive filtering, we introduce \textbf{Forecast}, a recurrent architecture built on a simple rule: \emph{today's query is tomorrow's key}.
At each step, every head adds a memory readout to a local prediction of the next latent observation, and one step later reuses that same query as its write key.
This tying guarantees that the delta rule corrects the exact prediction made before the observation arrived with minimum Frobenius-norm change before retention, aligns read and write coordinates by construction, and reduces algebraically to a single chunk-parallel gated delta scan per layer with fixed-size state.
Controlled ablations decoupling key timing from query reuse inside Gated DeltaNet confirm that cross-step query tying uniquely improves perplexity, retrieval, and sensitivity to distant evidence with fewer parameters and higher throughput.
Trained on the same 100B tokens, our 1.3B Forecast model outperforms Gated DeltaNet and Gated DeltaNet-2 in WikiText-2 perplexity, in-context retrieval, length extrapolation across all six corpora, and end-to-end training throughput.
\end{abstract}

\section{Introduction}
\label{sec:introduction}

A Transformer with full self-attention can retrieve information from any earlier position \citep{vaswani2017attention}.
During decoding, both its key-value cache and the cost of each attention step grow linearly with context length.
State space models (SSMs) compress the history into a fixed-size state, keeping the cost per step constant \citep{gu2024mamba,dao2024transformers}.
Such a state can still hold a substantial amount of information.
At 16-bit precision, the memory matrices in a single layer of our 1.3B model occupy 512~KiB, enough space for approximately 262K token IDs.
The challenge is to decide what to retain and where to write it so that future queries can retrieve it.

\begin{figure}[t]
  \centering
  \includegraphics[width=\columnwidth]{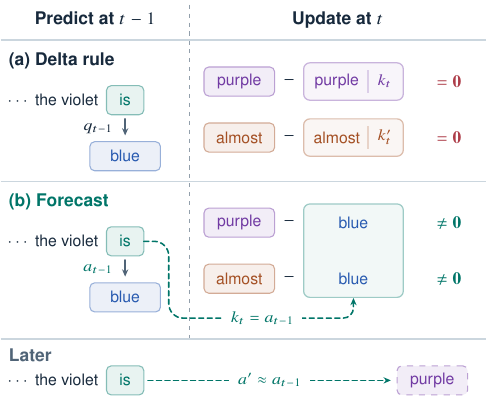}
  \caption{The head predicts \emph{blue} at \emph{is}. (a) Each incoming word can select a write key that already retrieves its target, so both residuals can vanish. (b) Forecast reuses the query $a_{t-1}$ as the write key and compares both continuations with the same prediction. Two distinct latent observations cannot both match it.}
  \label{fig:teaser}
\end{figure}

% Place the recurrence comparison on the page that introduces the delta rule.
\begin{table*}[t]
  \caption{State updates at position $t$. The baselines read $S_t^\top q_t$ after the update. Forecast writes at $a_{t-1}$ and reads $S_t^\top a_t$ at the unit query $a_t$, which becomes the write key at $t+1$. Keys and queries include feature maps and read scaling. Bold terms highlight the differences.}
  \label{tab:keys}
  \centering
  \papertablestyle
  \renewcommand{\arraystretch}{1.32}
  \begin{tabular}{p{\dimexpr.34\textwidth-2\tabcolsep\relax}p{\dimexpr.66\textwidth-2\tabcolsep\relax}}
    \toprule
    Method & State update \\
    \midrule
    DeltaNet \citep{yang2024parallelizing}
      & $S_t = S_{t-1} + \beta_t \boldsymbol{k_t}
         (v_t - S_{t-1}^\top \boldsymbol{k_t})^\top$ \\
    GDN \citep{yang2025gated}
      & $S_t = \boldsymbol{\rho_t} S_{t-1} + \beta_t k_t
         (v_t - \boldsymbol{\rho_t} S_{t-1}^\top k_t)^\top$ \\
    GDN-2 \citep{hatamizadeh2026gated}
      & $S_t = \boldsymbol{D_t} S_{t-1} + k_t
         \bigl(\boldsymbol{w_t}\odot v_t -
         S_{t-1}^\top \boldsymbol{D_t}(\boldsymbol{b_t}\odot k_t)\bigr)^\top$ \\
    Falcon-1 \citep{zhang2026fast}
      & $S_t = (1-\eta_t\xi_t) S_{t-1} + \eta_t \boldsymbol{k_{t-1}}
         (v_t - S_{t-1}^\top \boldsymbol{k_{t-1}})^\top$ \\
    \midrule
    Forecast
      & $S_t = \rho_t S_{t-1} + \rho_t\beta_t \boldsymbol{a_{t-1}}
         \bigl(y_t - \boldsymbol{m_{t-1}} - S_{t-1}^\top \boldsymbol{a_{t-1}}\bigr)^\top$ \\
    \bottomrule
  \end{tabular}
\end{table*}

In selective SSMs such as Mamba and Mamba-2, each input controls what to store or forget.
DeltaNet and Gated DeltaNet (GDN) apply the delta rule to individual associations in a memory matrix \citep{schlag2021linear,yang2024parallelizing,yang2025gated}.
Each head writes a fraction of the difference between its target and the value at the write key (Table~\ref{tab:keys}).

We identify a mismatch between what a delta-rule head predicts and what it corrects.
In particular, the update residual can vanish even when the head failed to predict the incoming observation (Figure~\ref{fig:teaser}).
To see why, consider how a recursive filter measures prediction error.
The \emph{innovation} is the difference between a new observation and the prediction made before it arrived \citep{kailath1974}.
In a standard delta layer, the memory matrix comes from the past, but the arriving token helps determine both the write key and the target.
The new key may already retrieve the target from that matrix even if the preceding query retrieved something else.

Consider the refrain in Figure~\ref{fig:teaser}.
The model reads \emph{The rose is red, the violet is} and expects \emph{blue}.
The next word is \emph{purple}.
When the refrain returns several stanzas later, the model must recall the color at \emph{is}, before it sees \emph{purple} again.
Now suppose a second version of the poem ends in \emph{the violet is almost purple}.
Both versions share the prefix through \emph{is}, so a head predicting the next representation must make the same prediction in both cases.
The words \emph{purple} and \emph{almost} can supply different write keys.
The same memory can already return the target for \emph{purple} at one key and the target for \emph{almost} at the other.
Both updates then have zero residual, even though a single prediction cannot match both distinct targets (Figure~\ref{fig:teaser}a).
The head can retrieve the representation of \emph{purple} once it sees \emph{purple}, one word too late to predict the color.

Choosing the key from the prefix fixes the address in advance \citep{zhang2026fast}.
There is still a choice of \emph{which} prefix address to use.
Suppose the head queried memory at \emph{is} to make its prediction.
A separate key computed at \emph{is} can retrieve a different estimate from the very same matrix.
The key also determines where the correction goes.
Even if we supply the correct error, writing it along a direction orthogonal to the original query leaves that query's readout unchanged.

We introduce \textbf{Forecast}, a state space model in which \emph{today's query is tomorrow's key} (Figure~\ref{fig:teaser}b).
Each head predicts the next latent observation by adding a memory readout to a local prediction.
The head keeps the query for one step.
When the observation arrives, the head compares what the local predictor missed with what memory supplied at that query.
The difference is exactly the error of the combined prediction.
The arriving token can then determine how much of the error to write at the original address and how much of the resulting state to retain.
When the refrain returns, a similar query at \emph{is} can retrieve the correction made on the first encounter.
The local predictor may still favor \emph{blue}.
If memory supplies part of the correction, the head needs to write only what it still missed.
If memory now supplies exactly what the local prediction lacks, the update residual vanishes.
This time, the head anticipated \emph{purple} before it saw the word.

Our contributions can be summarized as follows.
\begin{itemize}
  \item \textbf{Prediction and correction.}
  We derive the write key from two requirements.
  Reusing the previous query recovers the prediction error for every memory state.
  Writing along that query corrects a prescribed fraction of the error before retention with the smallest possible change to memory in Frobenius norm (Sections~\ref{sec:tying} and~\ref{sec:change}).
  \item \textbf{Parallel computation.}
  We separate the local residuals, which can be computed in parallel, from the memory readouts that depend on the state.
  This lets each Forecast layer use one chunk-parallel gated delta scan for training and fixed-size state for streaming inference (Section~\ref{sec:scan}).
  \item \textbf{Mechanism and empirical results.}
  In GDN, shifting the write key back one step substantially improves perplexity when the head reuses the query, but has little effect with an independent key projection.
  After 100B tokens, Forecast outperforms GDN and GDN-2 on WikiText-2, retrieval, length extrapolation, and training throughput.
  On PG-19, Forecast benefits from earlier text even with the most recent 8K tokens held fixed (Section~\ref{sec:exp_history}).
\end{itemize}

\section{Background}
\label{sec:background}

\subsection{Prediction errors in recursive filtering}
\label{sec:filtering}

A recursive filter uses its previous state $s_{t-1}$ to predict the next observation $y_t$.
The difference between $y_t$ and the prediction $\hat y_{t\mid t-1}$ is the \emph{innovation} \citep{kailath1974,sarkka2023bayesian}.
In the update
\begin{equation}
  s_t = f(s_{t-1}) + K_t(y_t - \hat y_{t\mid t-1}),
  \label{eq:filter}
\end{equation}
the gain $K_t$ determines how the innovation changes the state.
The prediction must be fixed before the observation arrives.
In a learned sequence model, the gain can depend on the observation itself.

\subsection{Delta-rule recurrent memory}
\label{sec:delta}

A delta-rule head stores associations between keys and values in a matrix $S_{t-1}\in\mathbb{R}^{d_k\times d_v}$ \citep{schlag2021linear,yang2024parallelizing}.
At position $t$, GDN first discounts the matrix by a scalar retention factor $\rho_t$ \citep{yang2025gated}.
It then updates the association at key $k_t$ toward the target $v_t$ with gain $\beta_t$ and reads at query $q_t$.
For $k_t,q_t\in\mathbb{R}^{d_k}$ and $v_t\in\mathbb{R}^{d_v}$, the update and readout are
\begin{equation}
  \begin{aligned}
    S_t &= \rho_t S_{t-1} + \beta_t k_t(v_t - \rho_t S_{t-1}^\top k_t)^\top,\\
    o_t &= S_t^\top q_t.
  \end{aligned}
  \label{eq:gdn}
\end{equation}
Setting $\rho_t=1$ recovers DeltaNet.
GDN-2 uses diagonal retention $D_t$ and separate erase and write gates $b_t$ and $w_t$ \citep{hatamizadeh2026gated}.

The key $k_t$ plays two roles in Equation~\eqref{eq:gdn}.
Inside the parentheses, it selects the estimate subtracted from $v_t$.
Outside, it sets the direction of the write.

In DeltaNet, GDN, and GDN-2, the incoming token helps form $k_t$ (Table~\ref{tab:keys}).
Even with $S_{t-1}$ fixed, two continuations of the same prefix can therefore select different estimates (Figure~\ref{fig:teaser}a).
In GDN, the incoming token can also change the estimate through $\rho_t$.
One way to fix the write address in advance is to compute the key from the prefix.

\subsection{Associating a prefix with its continuation}
\label{sec:prefix}

In test-time training, \citet{ouyang2026test} use an MLP activation as the key for the next position's representation.
Falcon-1 pairs $v_t$ with an independent prefix key $k_{t-1}$ in a fixed-size matrix \citep{zhang2026fast}.
DeltaNet-PC ties keys and queries for episodic recall, with separate write and query events \citep{morrill2026deltanetpc}.

A continuous neural cache queries past entries with the current hidden state, then stores that state as the key for the next token \citep{grave2017improving}.
Forecast follows the same addressing rule.
When the next latent observation arrives, its prediction error drives an update to a fixed-size matrix at the previous query.

In a delta update, a separate key can retrieve a different estimate even if it comes from the same prefix.
A write along that key may have little effect on the original readout.

Before retention, which key makes the update residual equal to the prediction error for every memory state?
Which write direction achieves a prescribed correction at the query with the smallest change to memory?

\section{Forecast}
\label{sec:forecast}

\subsection{From update residuals to prediction errors}
\label{sec:tying}

Each Forecast head predicts a latent observation $y_t=W_y x_t$, where $x_t$ is the normalized input to the layer at position $t$.
At $t-1$, a short window of layer inputs supplies a local prediction $m_{t-1}$ and a unit query $a_{t-1}$.
The head predicts $y_t$ by adding the memory readout to $m_{t-1}$,
\begin{equation}
  p_{t-1}=m_{t-1}+S_{t-1}^\top a_{t-1}.
  \label{eq:forecast}
\end{equation}
Thus $p_{t-1}$ plays the role of $\hat y_{t\mid t-1}$ in Equation~\eqref{eq:filter}.
The model learns both the observation projection and the predictor through the next-token loss alone.

In Figure~\ref{fig:teaser}, the words stand for latent representations.
The local predictor may favor the familiar ending \emph{blue}, while memory can recall an earlier occurrence of \emph{purple}.
Here \emph{local} refers to the window at this layer.
Its inputs can already encode earlier context from lower layers.

Once $y_t$ arrives, the \emph{local residual} $r_t=y_t-m_{t-1}$ tells us what memory would have needed to supply.
Subtracting what memory actually supplied gives the \emph{prediction error}
\[
  e_t=y_t-p_{t-1}=r_t-S_{t-1}^\top a_{t-1}.
\]
A large local residual can therefore coexist with a small prediction error.

When does a delta update use this prediction error?
To isolate the role of the key, we fix the target at $r_t$ and consider the write before retention.
At a candidate key $k_t$, the update residual is $\delta_t(k_t)=r_t-S_{t-1}^\top k_t$.
Adding and subtracting the original readout gives
\begin{equation}
  \underbrace{\delta_t(k_t)}_{\text{update residual}}
  =
  \underbrace{e_t}_{\text{prediction error}}
  +
  \underbrace{S_{t-1}^\top(a_{t-1}-k_t)}_{\text{address mismatch}}.
  \label{eq:gap}
\end{equation}
The last term can cancel a nonzero prediction error.
Suppose the query at \emph{is} returns zero, so $e_t=r_t$.
If the key supplied by \emph{purple} retrieves the entire nonzero $r_t$, the update residual vanishes.
The same memory can do this for \emph{almost} at a different key.

If both continuations use one key from the shared prefix, their update residuals differ by exactly the difference between the two observations.
They can no longer both vanish.
The shared key can still retrieve a different estimate from the one used at \emph{is}.

\begin{proposition}[Recovering the prediction error]
\label{prop:closure}
For fixed addresses, $\delta_t(k_t)=e_t$ for every matrix $S_{t-1}$ if and only if $k_t=a_{t-1}$.
\end{proposition}

Different addresses can return the same value for a particular state.
Reusing the previous query guarantees equality as the state changes.
Appendix~\ref{app:math} proves the result and constructs the two continuations explicitly.

\begin{figure*}[t]
  \centering
  \includegraphics[width=\textwidth]{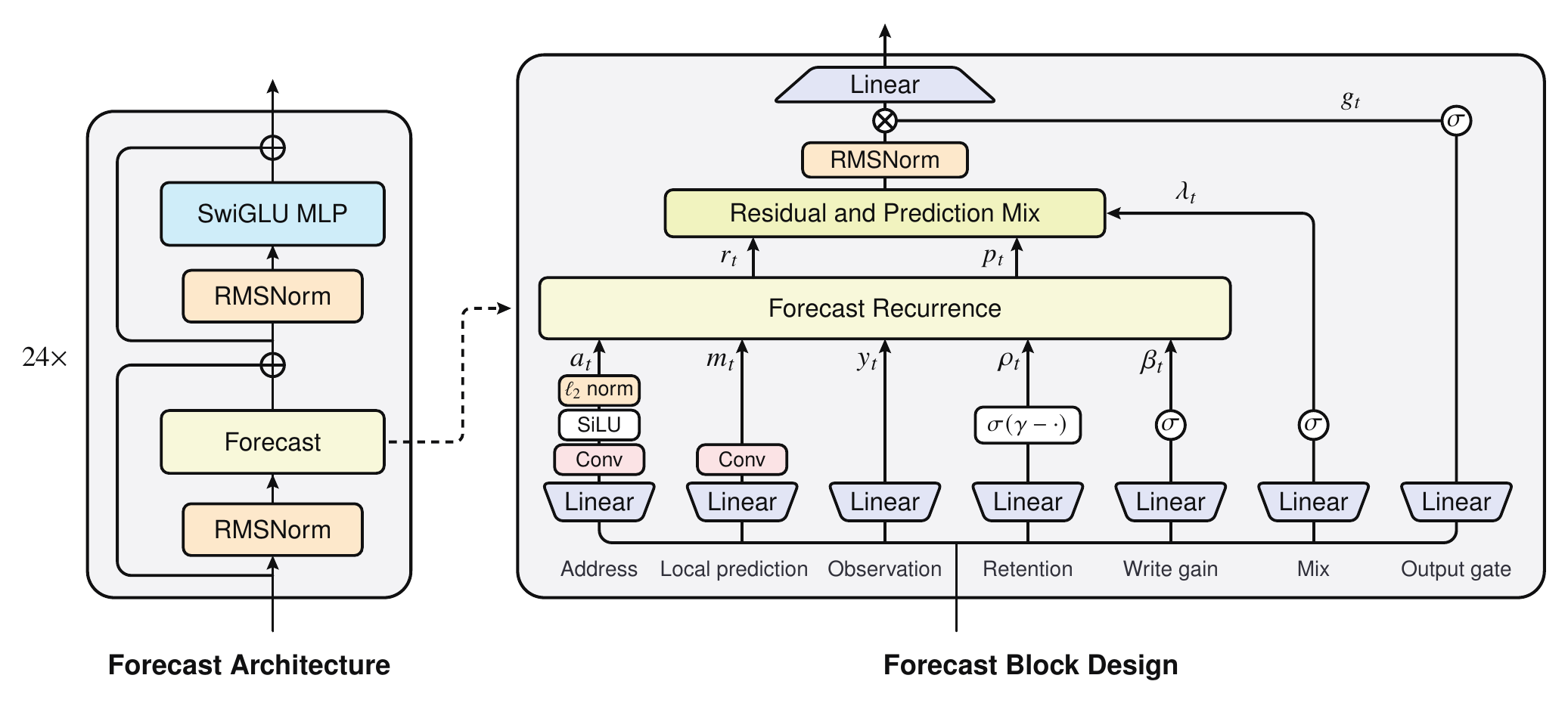}
  \caption{Forecast architecture and recurrent block. The head writes at the previous query and reads at the current one. Short convolutions produce the address and local prediction. The retention gate uses a fixed offset $\gamma$. The layer mixes the local residual $r_t$ with the next prediction $p_t$ before output gating.}
  \label{fig:block}
\end{figure*}

\subsection{Correcting memory at the original query}
\label{sec:change}

The key also determines how much of the write reaches the original query.
Before retention, a delta update $\beta_t k_t\delta_t(k_t)^\top$ changes the readout at $a_{t-1}$ by
\[
  \beta_t(a_{t-1}^\top k_t)\,\delta_t(k_t).
\]
Even if we supply $e_t$ directly, a write orthogonal to $a_{t-1}$ leaves that readout unchanged.

We want the prediction at the original query to move a fraction $\beta_t$ of the way toward $y_t$.
Holding $m_{t-1}$ fixed, an increment $D$ to the memory matrix changes that prediction by $D^\top a_{t-1}$.
Following the minimum disturbance principle in adaptive filtering \citep{haykin1996adaptive}, we solve
\begin{equation}
  \min_D \|D\|_F^2
  \quad \text{subject to} \quad D^\top a_{t-1}=\beta_t e_t.
  \label{eq:min_change}
\end{equation}

\begin{proposition}[Minimum-norm correction]
\label{prop:alignment}
For a unit query $a_{t-1}$, the unique solution of Equation~\eqref{eq:min_change} is
\begin{equation}
  D_*=\beta_t a_{t-1}e_t^\top .
  \label{eq:write}
\end{equation}
\end{proposition}

The constraint fixes each column's component along $a_{t-1}$.
Orthogonal components only increase the norm.
Thus the same query determines both the error in Proposition~\ref{prop:closure} and the direction of the smallest write.

At another query $a'$, this write changes the readout by
\begin{equation}
  D_*^\top a'=\beta_t(a_{t-1}^\top a')e_t.
  \label{eq:alignment}
\end{equation}
A matching query receives the prescribed correction $\beta_t e_t$ before retention.
An orthogonal query receives none.

\subsection{The Forecast recurrence}
\label{sec:recurrence}

Forecast keeps $a_{t-1}$ and $m_{t-1}$ until $y_t$ arrives.
Applying retention after the correction lets the head measure the error on the matrix that produced the prediction.
It then reads at $a_t$ to predict $y_{t+1}$.
The recurrence is
\begin{equation}
  \begin{aligned}
    r_t &= y_t-m_{t-1},\\
    e_t &= r_t-S_{t-1}^\top a_{t-1},\\
    S_t &= \rho_t\bigl(S_{t-1}+\beta_t a_{t-1}e_t^\top\bigr),\\
    p_t &= m_t+S_t^\top a_t.
  \end{aligned}
  \label{eq:update}
\end{equation}
The prefix fixes the prediction and its address.
The arriving input $x_t$ sets two scalar gates $\beta_t,\rho_t\in(0,1)$ per head.
The write gain $\beta_t$ specifies the fraction of the error to correct.
The retention factor $\rho_t$ discounts the entire updated matrix, including the new write.
Thus \emph{purple} and \emph{almost} can lead to different update strengths at the same address.

Return to the zero readout at \emph{is} in Section~\ref{sec:tying}.
Suppose the refrain repeats at $j$ with the same query $a_j=a_{t-1}$ and the same local residual $r_{j+1}=r_t$ for \emph{purple}.
If the write keys from $t+1$ through $j$ are orthogonal to that query, only retention attenuates the first correction.
The next error is
\[
  e_{j+1}=(1-c)r_t,\qquad c=\beta_t\prod_{\ell=t}^j\rho_\ell .
\]
Memory now supplies a fraction $c$ of the same local residual.

To isolate the effect of this write, fix the layer inputs and skip only the correction at $t$, so $\widetilde S_t=\rho_t S_{t-1}$. 
Each trajectory computes its own subsequent errors.
For arbitrary intervening keys, the predictions differ by
\[
  p_j-\widetilde p_j=c_{jt}e_t,\qquad j\ge t.
\]
Queries and gates determine $c_{jt}$ (Equation~\eqref{eq:intervention}).
In the refrain, $c_{jt}=c$.
If one key at $\ell$ matches the query while the others remain orthogonal, $c_{jt}$ falls to $(1-\beta_\ell)c$.

\subsection{Parallel computation and model architecture}
\label{sec:scan}

All local residuals $r_t$ can be computed in parallel from the layer inputs.
To obtain $e_t$, we still need to subtract the readout $S_{t-1}^\top a_{t-1}$.
We perform this subtraction inside the gated delta scan \citep{yang2024parallelizing,yang2025gated}.

The scan in Equation~\eqref{eq:gdn} discounts the matrix first.
With key $a_{t-1}$ and target $r_t$, its residual would be
\[
  r_t-\rho_t S_{t-1}^\top a_{t-1}
  =\rho_t e_t+(1-\rho_t)r_t.
\]
The last term would trigger a write even for a correct prediction whenever $r_t\ne 0$.
To remove it, we scale the target by the same retention factor and set
\begin{equation}
  q_t=a_t,\qquad k_t=a_{t-1},\qquad v_t=\rho_t r_t.
  \label{eq:scan_map}
\end{equation}
The scan residual is now $\rho_t e_t$, so the update is exactly Equation~\eqref{eq:update}.
One chunk-parallel scan returns $S_t^\top a_t$ at every position.
Adding $m_t$ gives $p_t$.
For streaming inference, each head carries the matrix, the previous query and local prediction, and two fixed-size convolution caches.

\paragraph{The Forecast block.}
Figure~\ref{fig:block} shows how the recurrence fits into a language model.
Separate width-four causal depthwise convolutions produce the address features and the local prediction.
We apply SiLU and head-wise $\ell_2$ normalization to the address features.

The error $e_t$ controls the memory update.
The local residual $r_t$ tells the next layer how the observation differed from the local prediction, even when memory anticipated \emph{purple} exactly.
Each head uses a scalar gate $\lambda_t$ to mix $r_t$ with its prediction for the next position,
\[
  (1-\lambda_t)r_t+\lambda_t p_t.
\]
We apply RMSNorm \citep{zhang2019rms} and a channel-wise output gate, then project the concatenated heads.
A SwiGLU feedforward sublayer follows \citep{shazeer2020glu}.
Both sublayers use pre-normalization and residual connections.
Appendix~\ref{app:setup_models} gives the full parameterization.

\begin{table}[!t]
  \caption{Model configurations for the 100B-token comparison. Parameter counts include vocabulary embeddings.}
  \label{tab:arch}
  \centering
  \papertablestyle[3pt]
  \begin{tabular*}{\columnwidth}{!{\extracolsep{\fill}}lrrrrrr}
    \toprule
    Model & Layers & Width & Heads & $d_k/d_v$ & FFN & Params (B) \\
    \midrule
    GDN & 16 & 2,400 & 9 & 200/400 & 5,888 & 1.309 \\
    GDN-2 & 18 & 2,304 & 16 & 128/128 & 6,208 & 1.450 \\
    Forecast & 24 & 2,048 & 16 & 128/128 & 4,928 & 1.298 \\
    \bottomrule
  \end{tabular*}
\end{table}

\section{Experiments}
\label{sec:experiments}

\begin{table*}[t]
  \caption{Word perplexity and zero-shot accuracy (\%). The average covers the nine accuracy tasks. In Tables~\ref{tab:zeroshot}--\ref{tab:longbench}, \textbf{bold} and \underline{underlining} mark the best and second-best results among the three models we trained.}
  \label{tab:zeroshot}
  \centering
  \papertablestyle[3.5pt]
  \begin{tabular*}{\textwidth}{!{\extracolsep{\fill}}l*{12}{r}}
    \toprule
    & \multicolumn{2}{c}{Perplexity $\downarrow$} & \multicolumn{9}{c}{Accuracy $\uparrow$} & \\
    \cmidrule(lr){2-3}\cmidrule(lr){4-12}
    Model & Wiki. & LMB. & LMB. & PIQA & Hella. & Wino. & ARC-e & ARC-c & OBQA & SIQA & BoolQ & Avg.\ $\uparrow$ \\
    \midrule
    Mamba-2 & 16.79 & 12.38 & 45.24 & 72.58 & 55.51 & 55.33 & 70.68 & 35.26 & 31.00 & 40.63 & 60.19 & 51.82 \\
    KDA & 16.81 & 11.68 & 48.13 & 72.09 & 55.75 & 55.72 & 70.83 & 35.92 & 30.40 & 40.99 & 60.67 & 52.28 \\
    Mamba-3 (SISO) & 16.30 & 12.99 & 45.06 & 72.31 & 55.58 & 56.20 & 70.45 & 34.56 & 31.00 & 41.76 & 55.90 & 51.42 \\
    Mamba-3 (MIMO) & 16.45 & 11.66 & 47.82 & 72.36 & 56.49 & 55.78 & 72.38 & 38.07 & 30.00 & 40.89 & 57.74 & 52.39 \\
    \midrule
    GDN & 16.44 & \underline{12.07} & \textbf{47.23} & \textbf{73.72} & \textbf{58.98} & 57.70 & \textbf{72.39} & \textbf{38.23} & \underline{29.20} & \underline{41.04} & \textbf{62.57} & \textbf{53.45} \\
    GDN-2 & \underline{16.12} & \textbf{11.85} & \underline{46.98} & 72.63 & 57.47 & \textbf{61.17} & 70.08 & \underline{36.60} & 28.00 & 40.07 & \underline{62.51} & \underline{52.83} \\
    Forecast & \textbf{15.37} & 13.25 & 44.56 & \underline{73.23} & \underline{58.38} & \underline{57.93} & \underline{71.21} & 36.52 & \textbf{29.80} & \textbf{41.25} & 61.59 & 52.72 \\
    \bottomrule
  \end{tabular*}
\end{table*}

\begin{table*}[t]
  \caption{In-context retrieval accuracy (\%) with a 2K context budget. The average weights all six tasks equally.}
  \label{tab:retrieval}
  \centering
  \papertablestyle[3.5pt]
  \begin{tabular*}{\textwidth}{!{\extracolsep{\fill}}lrrrrrrr}
    \toprule
    Model & SWDE & SQuAD & FDA & TriviaQA & NQ & DROP & Avg.\ $\uparrow$ \\
    \midrule
    Mamba-2 & 17.24 & 32.38 & 14.53 & 58.35 & 18.91 & 19.60 & 26.84 \\
    KDA & 22.49 & 35.10 & 14.90 & 58.12 & 19.58 & 21.80 & 28.67 \\
    Mamba-3 (SISO) & 17.62 & 35.07 & 11.08 & 58.89 & 18.18 & 21.32 & 27.03 \\
    Mamba-3 (MIMO) & 16.68 & 36.65 & 17.44 & 59.06 & 19.16 & 21.08 & 28.35 \\
    \midrule
    GDN & \underline{32.05} & 36.38 & 27.25 & 60.66 & \underline{22.68} & \underline{22.28} & \underline{33.55} \\
    GDN-2 & 26.34 & \textbf{36.85} & \underline{27.61} & \underline{61.49} & 22.33 & 21.95 & 32.76 \\
    Forecast & \textbf{34.77} & \underline{36.75} & \textbf{39.24} & \textbf{61.91} & \textbf{23.76} & \textbf{24.25} & \textbf{36.78} \\
    \bottomrule
  \end{tabular*}
\end{table*}

\begin{table*}[!t]
  \caption{LongBench scores on 14 English tasks with a 16K input budget. We report the unweighted mean across tasks.}
  \label{tab:longbench}
  \centering
  \papertablestyle[3.5pt]
  \begin{tabular*}{\textwidth}{!{\extracolsep{\fill}}l*{15}{r}}
    \toprule
    & \multicolumn{3}{c}{Single-doc QA} & \multicolumn{3}{c}{Multi-doc QA} & \multicolumn{3}{c}{Summarization} & \multicolumn{3}{c}{Few-shot} & \multicolumn{2}{c}{Code} & \\
    \cmidrule(lr){2-4}\cmidrule(lr){5-7}\cmidrule(lr){8-10}\cmidrule(lr){11-13}\cmidrule(lr){14-15}
    Model & NQA & QQA & MFQ & HQA & 2WM & MuS & GvR & QMS & MNs & TRC & TQA & SSM & LCC & RBP & Avg.\ $\uparrow$ \\
    \midrule
    RetNet & 12.1 & 10.7 & 19.1 & 10.7 & 18.0 & 5.8 & 4.8 & 15.8 & 7.9 & 19.0 & 18.0 & 12.8 & 14.1 & 17.9 & 13.2 \\
    HGRN2 & 10.7 & 12.1 & 19.1 & 11.3 & 15.7 & 6.0 & 5.2 & 15.1 & 9.2 & 16.0 & 15.8 & 10.3 & 18.6 & 20.8 & 13.5 \\
    Mamba & 13.0 & 10.1 & 20.4 & 10.1 & 16.7 & 6.0 & 7.2 & 15.9 & 8.4 & 23.1 & 21.9 & 11.2 & 17.9 & 19.0 & 14.6 \\
    DeltaNet & 12.9 & 10.8 & 21.5 & 10.9 & 13.2 & 5.1 & 6.5 & 13.5 & 7.2 & 15.5 & 23.3 & 11.6 & 17.6 & 20.3 & 13.6 \\
    Mamba-2 & 11.1 & 11.3 & 18.6 & 11.8 & 15.1 & 6.7 & 6.7 & 14.5 & 7.4 & 13.0 & 23.6 & 8.4 & 17.9 & 20.6 & 13.5 \\
    GDN & 14.1 & 14.0 & 23.3 & 13.7 & 14.4 & 5.8 & 7.5 & 16.4 & 7.9 & 30.0 & 22.4 & 23.0 & 18.7 & 22.1 & 16.6 \\
    \midrule
    GDN & \underline{2.54} & \underline{6.00} & \underline{13.98} & 5.20 & 8.67 & \underline{3.43} & \underline{6.11} & \textbf{18.99} & 9.04 & \underline{40.50} & \underline{26.27} & \textbf{29.07} & \textbf{22.11} & \underline{20.38} & \underline{15.16} \\
    GDN-2 & 2.25 & 5.59 & \textbf{14.28} & \textbf{5.63} & \textbf{8.75} & 3.36 & 5.05 & \underline{18.19} & \underline{9.20} & 25.50 & 23.24 & \underline{28.85} & 17.55 & 20.17 & 13.40 \\
    Forecast & \textbf{2.55} & \textbf{6.41} & 13.95 & \underline{5.23} & \textbf{8.75} & \textbf{3.44} & \textbf{11.29} & 18.03 & \textbf{12.95} & \textbf{41.50} & \textbf{26.64} & 26.77 & \underline{19.93} & \textbf{21.99} & \textbf{15.67} \\
    \bottomrule
  \end{tabular*}
\end{table*}

\paragraph{Training and evaluation.}
We train Forecast, GDN, and GDN-2 from scratch on the same 100B tokens of FineWeb-Edu.
All three models see the examples in the same order with a context length of 4,096.
Table~\ref{tab:arch} summarizes the models and Appendix~\ref{app:setup} describes training and evaluation.
Tables~\ref{tab:zeroshot}--\ref{tab:longbench} report our results in the lower rows.
The upper rows show published results for language modeling, zero-shot evaluation, and retrieval \citep{hatamizadeh2026gated} and for LongBench \citep{yang2025gated}.

\subsection{Language modeling and zero-shot evaluation}
\label{sec:exp_lm}

Forecast achieves the lowest WikiText-2 perplexity in Table~\ref{tab:zeroshot}.
Among the three models we trained, it also leads on OpenBookQA and Social IQA.
Across the nine zero-shot tasks, its average accuracy is close to that of GDN-2 and slightly below that of GDN.
GDN's largest advantage comes on LAMBADA, where the model must predict the final word of a passage.

\subsection{Retrieval and long-context generation}
\label{sec:exp_long}

\paragraph{In-context retrieval.}
Forecast leads on five of the six retrieval tasks, all within the training window (Table~\ref{tab:retrieval}).
The largest gains come from FDA and SWDE.
In both tasks, the query often repeats a field name that preceded the answer in the document.
As in Figure~\ref{fig:teaser}, the model encounters a familiar prefix and must recall what followed it.

\paragraph{LongBench.}
We next evaluate generation with up to 16K input tokens, four times the training context length.
Among the three models we trained, Forecast ranks first on nine of the fourteen tasks and has the highest average score (Table~\ref{tab:longbench}).
Its largest gains over GDN come from summarizing long reports in GovReport and combining news articles into a single summary in MultiNews.
Forecast also outperforms both baselines on repository-level code completion in RepoBench-P.

\begin{figure*}[!t]
  \centering
  \includegraphics[width=\textwidth]{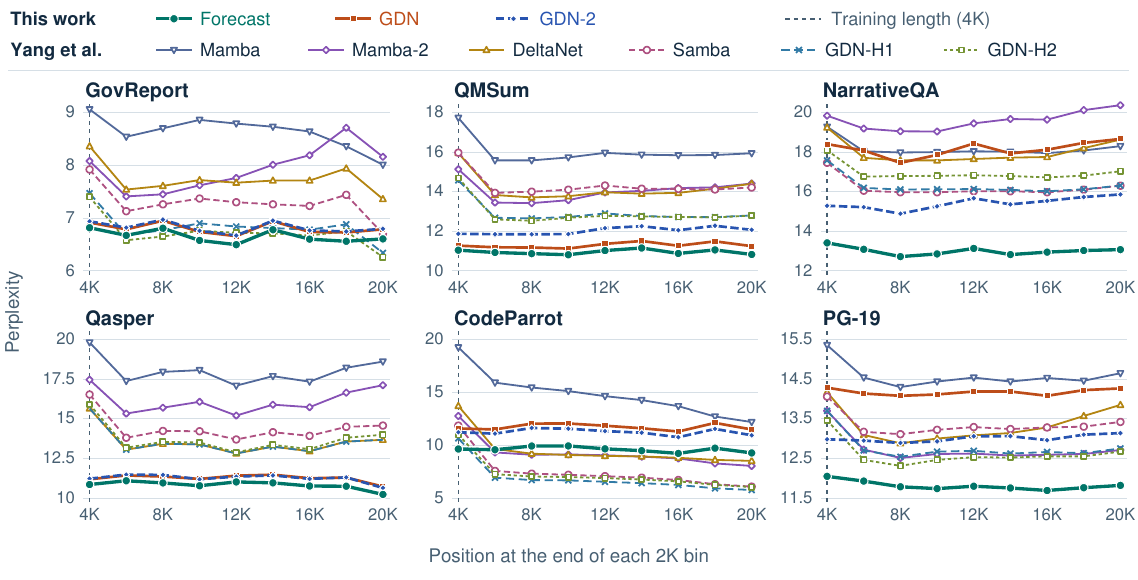}
  \caption{Perplexity by position on six corpora. Filled markers show our three models evaluated on the same text blocks. Open markers show the curves from \citet{yang2025gated}. The vertical line marks the 4K training length.}
  \label{fig:extrapolation}
\end{figure*}

\subsection{Length extrapolation}
\label{sec:exp_extrap}

We evaluate continuous text prediction beyond the training window on six corpora spanning books, code, and long documents.
We measure perplexity in successive 2K windows up to position 20K, five times the training length (Appendix~\ref{app:extra_100b}).
Forecast has lower perplexity than both GDN and GDN-2 at every plotted position (Figure~\ref{fig:extrapolation}).
On all six corpora, its relative advantage over each baseline is larger at 20K than at 4K.

\begin{figure*}[!t]
  \centering
  \includegraphics[width=\textwidth]{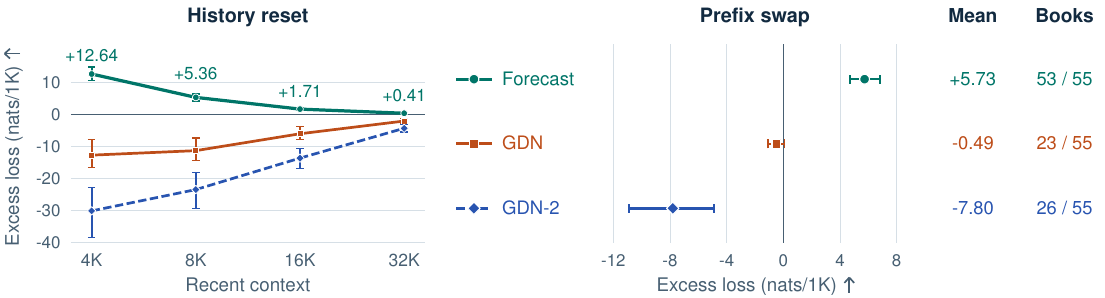}
  \caption{Distant context on 55 PG-19 test books after 100B training tokens. We truncate the history (left) or swap the first 52K tokens between books (right). Excess loss is the loss on the same 4K targets after each intervention minus the loss with the original 60K history. Higher values favor the original text. Bars show paired 95\% bootstrap intervals. The last column counts books with positive excess loss after the swap.}
  \label{fig:history}
\end{figure*}

\subsection{The value of distant context}
\label{sec:exp_history}

Successive points in Figure~\ref{fig:extrapolation} cover different text.
To isolate the effect of history, we take one 64K passage from each of the 55 eligible PG-19 test books \citep{rae2020compressive} and score the same final 4K tokens under teacher forcing.

Extending history from 8K to 60K lowers loss on 52 of 55 books for Forecast, 3 for GDN and 4 for GDN-2 (Figure~\ref{fig:history}).
Mean loss rises for both baselines but falls at every extension for Forecast, even from 32K to 60K.

\paragraph{Controlling for length.}
We swap the first 52K tokens between books, keeping the last 8K of context fixed.
Forecast favors the original prefix on 53 of 55 books.
Only Forecast incurs higher mean loss after the swap.

\paragraph{Repeated prefixes.}
Inspired by the refrain in Figure~\ref{fig:teaser}, we examine three-token sequences last seen in the distant text.
Forecast's gain per token is nearly eight times as large when the next token also repeats as when it differs.
These cases account for about one eighth of the total gain over the swapped prefix (Appendix~\ref{app:history}).

\paragraph{Distant writes.}
Effective attention identifies heads that use distant context in all three models.
Removing their early writes raises loss most in Forecast (Appendix~\ref{app:ablation_attention}).

\subsection{Write timing and query reuse}
\label{sec:exp_mech}

We vary the write key in a 125M GDN, choosing an independent key or the query at the current or previous step (Table~\ref{tab:keys_ablation}).
All variants retain GDN's gates, target $v_t$, and post-update read at $q_t$.
Writing at $q_{t-1}$ gives the residual $v_t-\rho_t S_{t-1}^\top q_{t-1}$.
Forecast adds a local predictor and sets $v_t=\rho_t r_t$ to recover $\rho_t e_t$ (Equation~\eqref{eq:scan_map}).

\begin{table*}[t]
  \caption{125M GDN after 1.05B tokens. We report mean accuracy (\%) on the tasks in Table~\ref{tab:retrieval} and throughput on one ZW810E.}
  \label{tab:keys_ablation}
  \centering
  \papertablestyle
  \begin{tabular*}{\textwidth}{!{\extracolsep{\fill}}lrrrrrrr}
    \toprule
    & & & \multicolumn{4}{c}{Token perplexity $\downarrow$} & \\
    \cmidrule(lr){4-7}
    Write key & Params (M) & Ktok/s $\uparrow$ & FineWeb-Edu & WikiText-2 & PG-19 16K & PG-19 64K & Retrieval $\uparrow$ \\
    \midrule
    $k_t$ (GDN) & 125.79 & 70.43 & 26.885 & 29.358 & 41.203 & \underline{42.815} & 6.45 \\
    $k_{t-1}$ (previous key) & 125.79 & 69.73 & \underline{26.879} & \underline{29.141} & \underline{41.098} & 43.105 & \underline{6.89} \\
    $q_t$ (current query) & 118.67 & \textbf{74.30} & 27.954 & 31.382 & 45.190 & 45.753 & 6.47 \\
    $q_{t-1}$ (previous query) & 118.67 & \underline{73.49} & \textbf{26.291} & \textbf{27.226} & \textbf{38.275} & \textbf{41.011} & \textbf{7.87} \\
    \bottomrule
  \end{tabular*}
\end{table*}

\begin{figure}[t]
  \centering
  \includegraphics[width=\columnwidth]{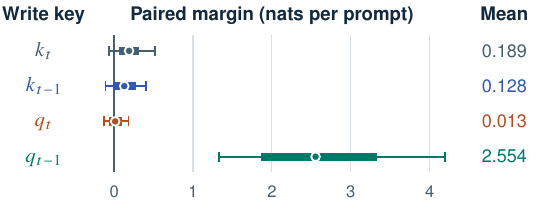}
  \caption{Paired margins for 1,260 answer swaps at 67K--125K tokens. Dots mark means, thick bars the central 90\%, and thin lines the range. Each set of 45 pairs shares ten prompts.}
  \label{fig:swaps}
\end{figure}

\paragraph{The effect of timing.}
At step 2,000, shifting the independent key has little effect on perplexity.
Writing at $q_t$ raises perplexity over GDN, while $q_{t-1}$ gives the lowest perplexity and highest retrieval accuracy.
Both query variants omit the key projection and its convolution and start from identical weights.
At this checkpoint, $q_{t-1}$ gives lower loss than $q_t$ on all 175 examples.
Shifting the query reduces loss more than shifting the independent key in all four evaluations at steps 384 and 2,000 (Table~\ref{tab:interactions}).
All eight paired 95\% confidence intervals for this interaction exclude zero.

\paragraph{Sensitivity to distant evidence.}
We ask each model to recall a ten-digit number given 67K to 125K tokens earlier.
Cyclic rotations change the answer while preserving digit counts.
Comparing correct and swapped answer pairs cancels fixed answer preferences (Equation~\eqref{eq:swap_pair}).
Both GDN and $q_{t-1}$ favor the correct assignment in nearly every pair.
Writing at $q_{t-1}$ increases the mean log-likelihood margin more than thirteenfold over GDN.
Every margin for $q_{t-1}$ exceeds the largest margin of any other variant (Figure~\ref{fig:swaps}).

The same answer can still rank first in both prompts.
Among ten candidates, $q_{t-1}$ ranks the correct number first on 149 of 280 prompts, versus 37 for GDN.
Each digit score assumes a leading space and the preceding digits.
At these distances, greedy decoding always starts with \emph{the} and produces no digits (Appendix~\ref{app:ablation_swaps}).

\paragraph{Write timing in natural text.}
For both key sources, shifting back one step turns the mean benefit of history beyond 8K from negative to positive.
The previous query gives the largest gain, helping on 24 of 32 PG-19 books (Table~\ref{tab:resets}).

\paragraph{When to set the write gain.}
We train two early 125M Forecast models without learned convolutions from identical weights on the same 201M tokens.
Both write at $a_{t-1}$ with target $r_t$.
Using $x_t$ instead of $x_{t-1}$ to set $\beta_t$ lowers perplexity by 2.8\% to 4.0\% across three corpora (Table~\ref{tab:gain_target}).
We then permute gains in each frozen model.
Matching the current token raises loss less than matching the preceding token for gains from $x_t$.
The pattern reverses for $x_{t-1}$ (Appendix~\ref{app:ablation_gain}).
This supports letting the prefix select the address and the arriving input set the gain.

\paragraph{What to pass to the next layer.}
When the head predicts \emph{purple} correctly, $e_t$ vanishes but $r_t$ preserves the difference from \emph{blue} (Figure~\ref{fig:teaser}).
Both models in the last pair of Table~\ref{tab:gain_target} update memory with $e_t$.
Mixing $p_t$ with $r_t$ instead of $e_t$ lowers perplexity on all three corpora and loss on 127 of 128 PG-19 passages.

\subsection{Training throughput}
\label{sec:exp_throughput}

\begin{figure}[t]
  \centering
  \includegraphics[width=\columnwidth]{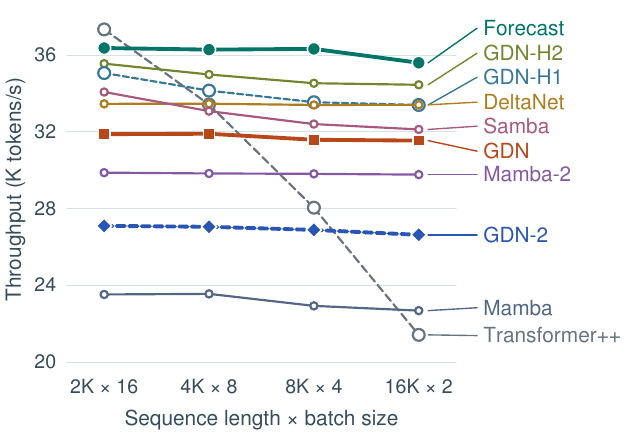}
  \caption{End-to-end training throughput on a single NVIDIA H800. We halve the batch size as sequence length doubles to keep 32,768 target tokens per step.}
  \label{fig:throughput}
\end{figure}

Forecast sustains nearly constant training throughput as sequence length increases from 2K to 16K (Figure~\ref{fig:throughput}).
It processes more tokens per second than GDN and GDN-2 at every measured length and leads all evaluated models from 4K onward.
Appendix~\ref{app:setup_throughput} describes the measurements.

\section{Conclusion}
\label{sec:conclusion}

Forecast uses the same address to make a prediction and to correct it one step later.
For a unit query, this gives the minimum-norm correction before retention.
In our GDN ablations, shifting the write address back one step lowers perplexity more when the head reuses the query than when it learns a separate key.
After 100B tokens, Forecast achieves lower WikiText-2 perplexity and higher mean retrieval accuracy than GDN and GDN-2.
With the most recent 8K tokens held fixed, replacing the earlier text with another book's prefix raises Forecast's loss on 53 of 55 PG-19 books.

\paragraph{Limitations.}
We train each large model with one seed.
Our 125M GDN ablations measure two effects together.
Reusing the previous query aligns the write with the preceding read and changes how much of the write the current query reads back (Equation~\eqref{eq:readback}).

\section*{AI Use Statement}
Large language model assistants were used during research and manuscript preparation for code refactoring, experiment-script debugging, plotting assistance, data cross-checks, drafting and English prose editing.
The authors are responsible for the experimental design, analysis and claims in this paper.
All mathematical derivations, model implementations, experimental results, and claims in the paper were independently verified by the authors, who take full responsibility for the entire submission.

\section*{Impact Statement}
This paper presents work whose goal is to advance the field of Machine Learning through more effective and efficient recurrent sequence modeling architectures.
There are many potential societal consequences of advancing language modeling, none which we feel must be specifically highlighted here.

\renewcommand{\bibfont}{\interlinepenalty=10000}
\urlstyle{same}
\setlength{\bibsep}{4pt plus 1pt minus 1pt}
\bibliography{references}
\bibliographystyle{icml2027}

\flushcolsend
\clearpage
\appendix
\onecolumn
\section{Derivations and Proofs}
\label{app:math}

We first analyze one write and then follow its effect through later updates in the same head.
For a single step, write $S=S_{t-1}$, $a=a_{t-1}$, $m=m_{t-1}$, $y=y_t$, $\beta=\beta_t$, and $\rho=\rho_t$.
We use exact arithmetic and unit readout scale.
The unit-query results apply when the normalization floor is inactive.

\paragraph{Recovering the prediction error.}
The head predicted $p=m+S^\top a$.
With target $r=y-m$, a write at $k$ tests the estimate $m+S^\top k$.
The two errors differ by
\[
  \delta(k)-e
  =\bigl[y-(m+S^\top k)\bigr]-\bigl[y-(m+S^\top a)\bigr]
  =S^\top(a-k).
\]
For a given $S$, the errors agree exactly when $a-k$ lies in the null space of $S^\top$.
For fixed $a$ and $k$, choose a matrix with first column $a-k$.
The first component of the difference is then $\|a-k\|_2^2$.
Equality for every matrix therefore requires $k=a$, which also suffices.
This proves Proposition~\ref{prop:closure}.

For the two continuations in Figure~\ref{fig:teaser}, let orthogonal unit vectors $u,v\in\mathbb R^2$ represent \emph{purple} and \emph{almost}.
Choose
\[
  a=(u+v)/\sqrt{2},\qquad m=(u+v)/2,\qquad S=I_2-aa^\top .
\]
At \emph{is}, $S^\top a=0$, so the head predicts $m$ in both cases.
This vector plays the role of \emph{blue} in the figure.
For either observation $y\in\{u,v\}$, we have $aa^\top y=m$ and hence $S^\top y=y-m$.
A key $k=y$ therefore gives $\delta(y)=0$ even though $e=y-m\ne 0$ and $a^\top y=1/\sqrt{2}$.
Fixing $k=u$ in advance gives residuals $0$ and $v-u$.
Reusing $k=a$ recovers both prediction errors $u-m$ and $v-m$.

\paragraph{Minimum-norm correction.}
With $m$ fixed, an increment $D$ changes the prediction at $a$ by $D^\top a$ before retention.
For a unit query, $D_*=\beta a e^\top$ satisfies $D_*^\top a=\beta e$.
Every feasible increment is $D_*+B$ with $B^\top a=0$.
Since $\langle D_*,B\rangle_F=\beta e^\top B^\top a=0$,
\[
  \|D_*+B\|_F^2=\|D_*\|_F^2+\|B\|_F^2 .
\]
Only $B=0$ attains the minimum, proving Proposition~\ref{prop:alignment}.

A general delta write $\beta k\delta(k)^\top$ leaves error $e-\beta(a^\top k)\delta(k)$ at $a$.
For $k=a$ this reduces to $(1-\beta)e$.
After retention, $S_t=\rho(S+D_*)$, and the error at the original query becomes
\[
  y-(m+S_t^\top a)=(1-\rho\beta)e+(1-\rho)S^\top a.
\]
Even when $e=0$, retention can change the readout.
Comparing $S_t$ with $\rho S$ isolates the effect of the write at any query $a'$,
\[
  (S_t-\rho S)^\top a'=\rho\beta(a^\top a')e.
\]

\paragraph{Propagation of a correction through memory.}
Fix the input sequence to one layer so its queries, gates, and local residuals stay fixed.
Substituting $e_i=r_i-S_{i-1}^\top a_{i-1}$ into Equation~\eqref{eq:update} gives
\begin{equation}
  S_i=F_i S_{i-1}+\rho_i\beta_i a_{i-1}r_i^\top,
  \qquad F_i=\rho_i\bigl(I-\beta_i a_{i-1}a_{i-1}^\top\bigr).
  \label{eq:transition}
\end{equation}
Along the unit query $a_{i-1}$, $F_i$ scales the old state by $\rho_i(1-\beta_i)$.
In orthogonal directions, the factor is $\rho_i$.
Let $\Phi_{j,i}=F_j\cdots F_{i+1}$ denote the product of the intervening transitions, with $\Phi_{i,i}=I$.
Expanding from $S_0=0$ and reading at $a_j$ gives
\begin{equation}
  p_j-m_j=\sum_{i=1}^j c_{ji}r_i,
  \qquad c_{ji}=\rho_i\beta_i\,a_j^\top\Phi_{j,i}a_{i-1}.
  \label{eq:expansion}
\end{equation}
Thus $c_{ji}$ is the initial write strength $\rho_i\beta_i$ times the projection of the propagated key $\Phi_{j,i}a_{i-1}$ onto the unit query $a_j$.

\begin{samepage}
How much would the prediction change if the head skipped just the correction at $i$?
Set $\widetilde S_i=\rho_i S_{i-1}$ and resume the recurrence.
At each later step $\ell>i$, the two trajectories compute their own prediction errors but share the additive term in Equation~\eqref{eq:transition}.
Their difference $\Delta S_j=S_j-\widetilde S_j$ therefore satisfies
\[
  \Delta S_j=\Phi_{j,i}\Delta S_i
  =\rho_i\beta_i\Phi_{j,i}a_{i-1}e_i^\top .
\]
Projecting this difference onto $a_j$ gives the contribution of the correction at $i$,
\begin{equation}
  p_j-\widetilde p_j=\Delta S_j^\top a_j=c_{ji}e_i,\qquad j\ge i.
  \label{eq:intervention}
\end{equation}
\end{samepage}
The full readout in Equation~\eqref{eq:expansion} combines local residuals $r_i$.
The effect of skipping a write depends on the prediction error $e_i$.
If memory already supplied all of $r_i$, skipping that write leaves every later prediction in this layer unchanged.

In the refrain of Section~\ref{sec:recurrence}, $a_j=a_{i-1}$ and every intervening key is orthogonal to this unit query.
Thus $F_\ell a_{i-1}=\rho_\ell a_{i-1}$ for $i<\ell\le j$, giving $c_{ji}=\beta_i\prod_{\ell=i}^j\rho_\ell$.
The original readout was zero, so skipping the correction leaves $\widetilde p_j=m_j$.
With $r_{j+1}=r_i=e_i$, Equation~\eqref{eq:intervention} yields $e_{j+1}=(1-c_{ji})r_i$.
Replacing one intervening key at $\ell$ with $a_{i-1}$ multiplies $c_{ji}$ by $1-\beta_\ell$.
Appendix~\ref{app:ablation_attention} derives the same coefficients $c_{ji}$ from direct address matches and visualizes them in trained heads.

\paragraph{Parallel and streaming computation.}
Substituting Equation~\eqref{eq:scan_map} into the gated delta scan of Equation~\eqref{eq:gdn} gives
\begin{equation}
  v_t-(\rho_t S_{t-1})^\top k_t
  =\rho_t\bigl(y_t-m_{t-1}-S_{t-1}^\top a_{t-1}\bigr)
  =\rho_t e_t.
  \label{eq:scan_residual}
\end{equation}
With no further key normalization, the scan thus implements Equation~\eqref{eq:update}.
For positions $s$ through $u$, let $A,M,Y$ collect the queries, local predictions, and observations.
Using the previous segment's final query and local prediction, we compute
\[
\begin{aligned}
  K &= (a_{s-1},a_s,\ldots,a_{u-1}), & R &= Y-(m_{s-1},m_s,\ldots,m_{u-1}),\\
  (O,S_u)&=\operatorname{GatedDeltaScan}(A,K,\rho\odot R,\log\rho,\beta,S_{s-1}), & P &= M+O.
\end{aligned}
\]
We carry $(S_u,a_u,m_u)$ and both convolution caches across segments.
All start at zero, so the first key is zero and $S_1=0$.
Taking $s=u$ gives single-token decoding.
With two width-$w$ convolution caches, each head stores $d_kd_v+(w+1)(d_k+d_v)$ scalars.

\paragraph{Immediate readback in the GDN ablation.}
In Section~\ref{sec:exp_mech}, changing the write key also changes how much of the write the current query reads immediately.
With $B_t=\rho_t S_{t-1}$ and the common output scale omitted, Equation~\eqref{eq:gdn} gives
\begin{equation}
  S_t^\top q_t=B_t^\top q_t+\beta_t(q_t^\top k_t)(v_t-B_t^\top k_t).
  \label{eq:readback}
\end{equation}
Using the current unit query as the key fixes $q_t^\top k_t$ at one.
Using the previous query makes this factor depend on the similarity of adjacent queries.
Both variants retain GDN's value projection.

\paragraph{Paired margins for distant retrieval.}
In Section~\ref{sec:exp_mech}, we construct $n=10$ versions of each prompt by changing a number at a fixed distance from the question.
Let $s_{ij}$ be the log-likelihood of answer $j$ after the common leading space when the history contains number $i$.
The mean advantage of the correct answers over the swapped answers for a pair is
\begin{equation}
  \Delta_{ij}=\tfrac12(s_{ii}+s_{jj}-s_{ij}-s_{ji}).
  \label{eq:swap_pair}
\end{equation}
Any additive prompt offset $b_i$ or answer offset $c_j$ in $s_{ij}$ cancels.
Summing over unordered pairs counts each diagonal entry $n-1$ times and each off-diagonal entry once, giving
\[
  \frac{1}{\binom{n}{2}}\sum_{i<j}\Delta_{ij}
  =\frac1n\sum_{i=1}^n\left(s_{ii}-\frac{1}{n-1}\sum_{j\ne i}s_{ij}\right).
\]
The mean margin in Figure~\ref{fig:swaps} is the correct answer's average log-likelihood advantage over the nine alternatives.

\clearpage
\section{Experimental Setup}
\label{app:setup}

\subsection{Model configurations and pretraining}
\label{app:setup_models}

\paragraph{Forecast.}
For block input $h_t$, let $x_t=\operatorname{RMSNorm}(h_t)$ with $\epsilon=10^{-5}$.
The address and local prediction use independent, bias-free depthwise causal convolutions $C_a$ and $C_m$ of width four with zero left padding.
The projections for one head are
\[
\begin{aligned}
  z_t &= \operatorname{SiLU}\bigl(C_a(W_a x)_t\bigr), &
  a_t &= z_t/\max(\|z_t\|_2,10^{-6}), &
  m_t &= C_m(W_m x)_t, & y_t &= W_y x_t, \\
  \rho_t &= \sigma(\gamma-w_\rho^\top x_t-b_\rho), &
  \beta_t &= \sigma(w_\beta^\top x_t+b_\beta), &
  \lambda_t &= \sigma(w_\lambda^\top x_t), & g_t &= \sigma(W_g x_t).
\end{aligned}
\]
Here $\sigma$ denotes the logistic sigmoid.
Guided by preliminary experiments, we fix the offset at $\gamma=7$ to balance retention of past information with adaptation to new inputs.
When $w_\rho^\top x_t+b_\rho=0$, the scalar retention factor $\rho_t=\sigma(7)$ corresponds to a half-life of about 760 tokens.
At initialization, half the address channels select the current position and the other half select the preceding position.
All local prediction channels select the current position.
We train all convolution coefficients and initialize $w_\lambda$ to zero so that the two inputs to the mixture have equal weight.
For head $j$, the output is $u_t^{(j)}=g_t\odot\operatorname{RMSNorm}((1-\lambda_t)r_t+\lambda_t p_t)$.
The normalization scale is shared across heads within a layer.
The mixer returns $h'_t=h_t+W_o\operatorname{concat}_j u_t^{(j)}$.
A pre-normalized SwiGLU sublayer with a residual connection completes the block.
The final RMSNorm feeds a vocabulary projection tied to the input embedding.

\paragraph{Baselines.}
GDN uses the GatedDeltaNet layer from Flash Linear Attention 0.5.0 \citep{yang2024fla} with width-four convolutions on queries, keys, and values.
It shares the input and output embeddings.
GDN-2 uses the authors' recurrent configuration with separate vocabulary matrices.
Its recurrent blocks contain 1.303B parameters, bringing the total to 1.450B with embeddings and final normalization.
In both baselines, we exclude the log decay parameter and time step bias from weight decay.

\paragraph{Training data and optimization.}
We tokenize the 100BT sample of FineWeb-Edu \citep{penedo2024fineweb} with the 32K Llama 2 vocabulary, append an end-of-sequence token to each document, and pack documents into sequences of 4,096 tokens.
Each sequence starts with an empty state.
The three large models use the same data shards and sample order with seed 3407.
Each update covers 524,288 target tokens, except the last update, which brings the total to 100B after 190,735 steps.
We use BF16 mixed precision and AdamW with $\beta_1=0.9$, $\beta_2=0.95$, weight decay $0.1$, and gradient norm clipping at $1.0$.
The learning rate increases linearly to $4\times10^{-4}$ over the first 1B tokens and decays to $4\times10^{-5}$ on a cosine schedule.

\subsection{Training the 125M models}
\label{app:setup_125m}

The four GDN variants in Table~\ref{tab:keys_ablation} use 12 layers of width 768, 12 heads with $d_k=d_v=64$, a feedforward width of 2,368, and tied embeddings.
For $k_{t-1}$ and $q_{t-1}$, we shift the address after convolution, SiLU, and normalization.
The first key is zero and the last address carries over between segments of the same sequence.

We train each model on the same sequence of FineWeb-Edu examples with 128 sequences of length 4K per update.
The learning rate warms up to $4\times10^{-4}$ over 250 steps and follows a 25,000-step cosine schedule.
We evaluate at steps 384 and 2,000.

On one ZW810E we measure throughput every ten steps from step 400 to 2,000.
We exclude intervals with checkpoint writes and report the harmonic mean of the remaining rates.

\subsection{Evaluation}
\label{app:setup_eval}

We use the same evaluation examples for all three models in Table~\ref{tab:arch}.
For GDN-2, we use the authors' chunkwise kernel for both prefill and decoding.

\paragraph{Language modeling and zero-shot accuracy.}
On WikiText-2 \citep{merity2017pointer}, we score each target once in rolling 4,096-token windows.
The raw test split contains 62 documents with 314,843 target tokens and 241,335 words.
We score the last word of each of the 5,153 passages in the OpenAI version of LAMBADA \citep{paperno2016lambada}.
Greedy decoding must match every subword for the answer to count as correct.

Our zero-shot evaluation follows the task definitions in version 0.4.8 of the Language Model Evaluation Harness \citep{sutawika2025harness}.
Table~\ref{tab:zeroshot} averages accuracy over LAMBADA and eight multiple-choice tasks.
We use the validation sets of PIQA \citep{bisk2020piqa}, HellaSwag \citep{zellers2019hellaswag}, WinoGrande \citep{sakaguchi2020winogrande}, Social IQA \citep{sap2019socialiqa}, and BoolQ \citep{clark2019boolq}.
We use the test sets of ARC-Easy and ARC-Challenge \citep{clark2018arc} and OpenBookQA \citep{mihaylov2018openbookqa}.
We rank choices by log-likelihood, dividing by the number of characters only on HellaSwag.

\paragraph{In-context retrieval.}
We use the single-pass evaluation of \citet{arora2024jrt} on 12,077 examples across SWDE, SQuAD, FDA, TriviaQA, Natural Questions, and DROP.
We use the task-specific cropping rules with a budget of 1,950 context tokens before prompt formatting.
TriviaQA and DROP keep the prefix, while the other tasks use a window around a matching field or answer when available.
We generate greedily for up to 48 tokens, stopping at a newline or an end-of-sequence token.
We check whether the first line contains a reference answer, ignoring case.

\paragraph{LongBench.}
We use greedy decoding on 3,350 examples from the 14 English tasks in Table~\ref{tab:longbench}, with the original prompts and generation limits \citep{bai2024longbench}.
For prompts longer than 16K tokens, we concatenate the decoded first and last 8K tokens and tokenize the result again.
Generation stops at the end-of-sequence token or the task limit.
On SAMSum a newline also ends generation after the first token.
We score the first line for TREC, TriviaQA, and SAMSum and the full response for the other tasks.
The six question answering tasks are NarrativeQA, Qasper, MultiFieldQA-en, HotpotQA, 2WikiMQA, and MuSiQue.
We use F1 for these tasks and for TriviaQA.
We use ROUGE-L for GovReport, QMSum, MultiNews, and SAMSum, classification accuracy for TREC, and code similarity for LCC and RepoBench-P.

\paragraph{Published results.}
The reference rows in Tables~\ref{tab:zeroshot} and~\ref{tab:retrieval} cover Mamba-2 \citep{dao2024transformers}, KDA \citep{kimi2025linear}, and two variants of Mamba-3 \citep{lahoti2026mamba3}.
Table~\ref{tab:longbench} also includes RetNet \citep{sun2023retentive}, HGRN2 \citep{qin2024hgrn2}, Mamba \citep{gu2024mamba}, DeltaNet \citep{yang2024parallelizing}, Mamba-2, and the published GDN result \citep{yang2025gated}.

\paragraph{Uncertainty across examples.}
We resample paired examples within each task 10,000 times with seed 3407.
For each resample, we average the task differences with equal weights.
The 2.5th and 97.5th percentiles give the intervals in Table~\ref{tab:paired}.
Each model was trained once, so these intervals describe variation across evaluation examples at fixed checkpoints.

\begin{table}[ht]
  \centering
  \caption{Mean score differences with paired 95\% confidence intervals. Accuracy differences are in percentage points.}
  \label{tab:paired}
  \papertablestyle
  \begin{tabular}{lrr}
    \toprule
    Evaluation & Forecast $-$ GDN & Forecast $-$ GDN-2 \\
    \midrule
    Zero-shot accuracy (9 tasks) & $-0.73\ [-1.35,-0.12]$ & $-0.12\ [-0.74,+0.53]$ \\
    Retrieval accuracy (6 tasks) & $+3.23\ [+2.38,+4.08]$ & $+4.02\ [+3.20,+4.86]$ \\
    LongBench (14 tasks) & $+0.51\ [-0.17,+1.19]$ & $+2.27\ [+1.53,+2.99]$ \\
    \bottomrule
  \end{tabular}
\end{table}

\subsection{Throughput measurement}
\label{app:setup_throughput}

We benchmark all models in Figure~\ref{fig:throughput} on the same NVIDIA H800, following the setup of \citet{yang2025gated}.
We use the configurations in Table~\ref{tab:arch} and local implementations of Transformer++, Mamba, Mamba-2, DeltaNet, Samba \citep{ren2025samba}, GDN-H1, and GDN-H2.
Each model starts from random initialization and uses PyTorch 2.9.1, BF16 mixed precision, and activation checkpointing at every layer.

After eight warmup steps, we time five intervals of five updates, synchronizing the GPU at each boundary.
Each step includes loading cached tokens, the forward pass, full-vocabulary cross-entropy, backpropagation, gradient clipping, and the AdamW update.
For each point we divide the total number of timed tokens by the total elapsed time across all timed intervals.

\subsection{Length extrapolation}
\label{app:extra_100b}

For Figure~\ref{fig:extrapolation}, we use the context passages from GovReport, QMSum, NarrativeQA, and Qasper in LongBench, the PG-19 test set, and a validation shard from the cleaned CodeParrot dataset \citep{codeparrot2021clean}.
Within each corpus we concatenate documents in source order, retaining repeated passages and prepending a beginning-of-sequence token to each document.
We divide the stream into nonoverlapping blocks of 20,480 tokens and reset the state at each block boundary.
We sample 256 CodeParrot blocks uniformly without replacement with seed 3407 and use all blocks from the other corpora.

All three models score the same 1,467 blocks.
For each successive window of 2,048 tokens, we pool the negative log-likelihood over valid targets across blocks and exponentiate the mean.
The point at 4K thus measures predictions in the second window.
The open markers reproduce the plotting coordinates for Figure~2 of \citet{yang2025gated}.
The published curves for DeltaNet and GDN-H1 coincide on Qasper.

\subsection{Distant context on PG-19}
\label{app:history}

\paragraph{Passages and targets.}
Figure~\ref{fig:history} includes all 55 PG-19 test books with at least 65,537 tokens.
We use a hash of the book identifier to select one contiguous window of 65,537 tokens per book.
Dropping the first token leaves 60K tokens of history and 4K targets, where K denotes 1,024 tokens.
Each model scores the same targets under teacher forcing, so every prediction within the final 4K sees the same preceding target tokens across conditions.

\paragraph{Resets and prefix swaps.}
We start from an empty state and read the last 4K, 8K, 16K, 32K, or all 60K tokens of history.
For the swap, we exchange all layers' recurrent states and convolution caches after the first 52K tokens, then resume each book with its own final 8K of context.
We sort the books by a hash of their identifiers, pair the first 52 in order, and rotate the prefixes of the last three.
All three models use the same assignments.

For each book we subtract the mean negative log-likelihood under the full history from that under each intervention.
We average the differences over books and report nats per 1,000 targets.
We form paired 95\% bootstrap intervals from 10,000 resamples, drawing individual books for resets and entire groups of books that exchange prefixes for swaps.
Each book has equal weight within a resample.

\paragraph{Repeated prefixes.}
In this exploratory analysis, we consider the three tokens preceding each target.
We require at least one occurrence of this sequence with a successor in the first 52K tokens and agreement among all such successors.
We exclude sequences already followed by a token in the recent 8K or the preceding targets.
We then group positions by whether the target matches the earlier successor.
On the test set, the original prefix reduces Forecast's loss relative to the swapped prefix by 32.63 nats per 1,000 targets in the matching group and 4.11 in the other group.
The 5,221 matching positions contribute 0.76 of the 5.73 nats saved per 1,000 targets overall.

\section{Additional Mechanism Experiments}
\label{app:ablation}

\subsection{Key timing and query reuse across checkpoints}
\label{app:ablation_keys}

We measure how the effect of shifting the write key depends on its source.
For each example, let $L_z$ denote the mean negative log-likelihood per token when the write key is $z$.
We measure the interaction as $(L_{q_{t-1}}-L_{q_t})-(L_{k_{t-1}}-L_{k_t})$.
A negative value means that shifting the query reduces loss more than shifting the independent key.
Perplexity in Table~\ref{tab:keys_ablation} weights tokens equally, while the interaction in Table~\ref{tab:interactions} gives each example equal weight within its corpus.
We resample paired examples 10,000 times to obtain the confidence intervals.
The 175 examples comprise 64 FineWeb-Edu sequences, 62 WikiText-2 documents, and two sets of PG-19 passages from 17 and 32 books.

\begin{table}[ht]
  \caption{Interaction between key timing and query reuse in nats per token, with paired 95\% confidence intervals.}
  \label{tab:interactions}
  \centering
  \papertablestyle
  \begin{tabular}{lrr}
    \toprule
    Corpus & Step 384 (201M tok) & Step 2,000 (1.05B tok) \\
    \midrule
    FineWeb-Edu (64 rows) & $-0.0823\ [-0.0948, -0.0707]$ & $-0.0611\ [-0.0684, -0.0538]$ \\
    WikiText-2 (62 docs) & $-0.1817\ [-0.2037, -0.1609]$ & $-0.1439\ [-0.1613, -0.1276]$ \\
    PG-19 16K (17 books) & $-0.1742\ [-0.2600, -0.1056]$ & $-0.1635\ [-0.2495, -0.1069]$ \\
    PG-19 64K (32 books) & $-0.1056\ [-0.1315, -0.0843]$ & $-0.1162\ [-0.1340, -0.0999]$ \\
    \bottomrule
  \end{tabular}
\end{table}

Writing at $q_t$ gives slightly lower perplexity than writing at $k_t$ at step 384, then higher perplexity on all four evaluations at step 2,000.
Writing at $q_{t-1}$ gives the lowest perplexity at both checkpoints.
The interaction is negative throughout (Table~\ref{tab:interactions}).

\subsection{Forecast block ablations}
\label{app:ablation_gain}

We train the 125M models in this section for 384 steps on the same 201M tokens.
The three comparisons in Table~\ref{tab:gain_target} use an earlier Forecast block without learned convolutions.
Half the address channels come from the current input and half from the preceding input.
A channel-wise gate mixes a residual with the next prediction $p_t$.
Each pair starts from identical weights.

\begin{table}[ht]
  \centering
  \caption{Write gain, memory target, and layer output in 125M Forecast. We report token perplexity on 1,024 held-out FineWeb-Edu sequences, 62 WikiText-2 documents, and 128 PG-19 passages. Bold marks the lower perplexity within each pair.}
  \label{tab:gain_target}
  \papertablestyle
  \begin{tabular}{llrrr}
    \toprule
    Comparison & Choice & FineWeb-Edu $\downarrow$ & WikiText-2 $\downarrow$ & PG-19 64K $\downarrow$ \\
    \midrule
    \multirow{2}{*}{Gain computed from}
      & Previous input $x_{t-1}$ & 71.493 & 85.466 & 117.493 \\
      & Current input $x_t$ & \textbf{69.507} & \textbf{82.355} & \textbf{112.785} \\
    \midrule
    \multirow{2}{*}{Memory target}
      & Observation $y_t$ & \textbf{71.849} & 86.365 & 123.354 \\
      & Local residual $r_t$ & 72.187 & \textbf{85.758} & \textbf{117.324} \\
    \midrule
    \multirow{2}{*}{Residual mixed with $p_t$}
      & Prediction error $e_t$ & 75.827 & 89.265 & 122.808 \\
      & Local residual $r_t$ & \textbf{72.187} & \textbf{85.758} & \textbf{117.324} \\
    \bottomrule
  \end{tabular}
\end{table}

\paragraph{When to set the gain.}
For the permutation experiment in Section~\ref{sec:exp_mech}, we freeze the first pair of models in Table~\ref{tab:gain_target}.
In layers 2 through 12, we permute the gains of all heads together across FineWeb-Edu positions that share either the current token or the preceding token.
We use the same positions for both permutations, retaining only those with a match under each rule.
For the model that computes the gain from $x_t$, matching the current token increases loss by 35.33 nats per 1,000 tokens, compared with 63.27 when matching the preceding token.
For the model that uses $x_{t-1}$, the corresponding increases are 55.26 and 21.38.

\paragraph{What to predict.}
In the last two pairs, the head scales the unit query by the square root of a learned scalar gain and reuses this scaled address for the next write.
In the second pair, we change only the memory target, keeping the local residual in the output sent to the next layer.
Predicting the residual lowers perplexity on WikiText-2 and especially on PG-19, while predicting the observation gives slightly lower perplexity on FineWeb-Edu.

\paragraph{What to pass to the next layer.}
The last two pairs share the checkpoint that uses $r_t$ both as the memory target and in the layer output.
In the last pair, we keep the memory target fixed and compare $(1-w_t)\odot r_t+w_t\odot p_t$ with $(1-w_t)\odot e_t+w_t\odot p_t$, where $w_t$ is the channel-wise gate.

\paragraph{Where to use short convolutions.}
We vary which of the three branches in Figure~\ref{fig:block} use width-four depthwise convolutions (Table~\ref{tab:conv_branches}).
Without an address convolution, we use the same two-token construction as in Table~\ref{tab:gain_target}.
We choose convolutions on the address and local prediction because this combination gives the lowest perplexity on both web samples and WikiText-2.
Adding an observation convolution gives slightly lower perplexity on PG-19 at 64K and requires a larger cache.

\begin{table}[ht]
  \caption{Token perplexity and streaming state size per sequence for different convolution placements. The two FineWeb-Edu samples contain 64 and 1,024 sequences. The PG-19 samples are the same as in Table~\ref{tab:keys_ablation}.}
  \label{tab:conv_branches}
  \centering
  \papertablestyle
  \begin{tabular}{lrrrrrr}
    \toprule
    Convolved branches & Web (dev) $\downarrow$ & Web (extra) $\downarrow$ & WikiText-2 $\downarrow$ & PG-19 16K $\downarrow$ & PG-19 64K $\downarrow$ & State (MiB) \\
    \midrule
    Address only & \underline{67.665} & \underline{64.875} & \underline{76.734} & \textbf{95.795} & \underline{98.683} & 2.355 \\
    Local prediction only & 67.875 & 65.072 & 77.082 & 96.204 & 99.060 & 2.364 \\
    Address + prediction & \textbf{67.556} & \textbf{64.803} & \textbf{76.346} & 96.027 & 98.858 & 2.426 \\
    All three & 67.770 & 65.073 & 76.735 & \underline{96.006} & \textbf{98.606} & 2.496 \\
    \bottomrule
  \end{tabular}
\end{table}

\subsection{Number retrieval and free generation}
\label{app:ablation_swaps}

We adapt the number retrieval task from InfiniteBench \citep{zhang2024infinitebench}.
Each of 28 positions has ten prompts with different ten-digit answers.
The last mention of the answer occurs 66,985 to 125,305 tokens before the end of the prompt.
The short version keeps only the evidence context and the query.
For the cyclic version, we rotate the digits of a single number to give every candidate the same digit counts.
Each position gives 45 unordered pairs from the same ten prompts.
Figure~\ref{fig:swaps} shows the resulting 1,260 margins computed with Equation~\eqref{eq:swap_pair}.

\begin{table}[ht]
  \caption{Correct answers out of 280 prompts at step 2,000. For centered scores, we subtract each candidate's mean score across the ten prompts at the same position before ranking.}
  \label{tab:swaps_detail}
  \centering
  \papertablestyle[4pt]
  \begin{tabular}{lrrrrrr}
    \toprule
    Write key & Short greedy & Short 10-way & Distant greedy & Distant 10-way & Cyclic 10-way & Centered (orig.\ / cyclic) \\
    \midrule
    $k_t$ (GDN) & 0 & 279 & 0 & \underline{31} & \underline{37} & \underline{268} / \underline{241} \\
    $k_{t-1}$ (previous key) & 0 & \textbf{280} & 0 & 28 & 29 & 146 / 164 \\
    $q_t$ (current query) & 0 & 274 & 0 & 28 & 27 & 81 / 50 \\
    $q_{t-1}$ (previous query) & \textbf{177} & \textbf{280} & 0 & \textbf{120} & \textbf{149} & \textbf{280} / \textbf{280} \\
    \bottomrule
  \end{tabular}
\end{table}

For candidate scoring we supply a leading space and sum the conditional log-probabilities of the ten digits.
Greedy decoding instead generates up to 12 tokens directly from the prompt.
With the short context, the model that reuses the previous query starts with the expected space and often completes the number (Table~\ref{tab:swaps_detail}).
With the full context, every model starts with the word \emph{the} and generates no digits.
The two evaluations therefore diverge at the first generated token.
Candidate scoring also supplies the preceding digits when scoring each successive digit.

\subsection{History resets in the 125M ablation}
\label{app:ablation_resets}

For the 125M models we score the final 4K tokens of a 64K passage from each of 32 books in the PG-19 training split.
We compare the full history with a reset followed by a replay of the preceding 8K or 32K tokens.
Positive differences in Table~\ref{tab:resets} indicate that the earlier text helped predict the targets.

\begin{table}[ht]
  \caption{Excess loss after a reset in nats per 1,000 tokens, with paired 95\% bootstrap intervals over 32 books.}
  \label{tab:resets}
  \centering
  \papertablestyle
  \begin{tabular}{lrrr}
    \toprule
    Write key & 8K reset $\uparrow$ & Positive at 8K & 32K reset $\uparrow$ \\
    \midrule
    $k_t$ (GDN) & $-0.539\ [-0.951, -0.207]$ & 10 / 32 & $-0.103\ [-0.233, +0.020]$ \\
    $k_{t-1}$ (previous key) & $\underline{+0.261}\ [+0.007, +0.603]$ & \underline{22 / 32} & $\mathbf{+0.111}\ [+0.014, +0.211]$ \\
    $q_t$ (current query) & $-0.098\ [-0.382, +0.118]$ & 18 / 32 & $\underline{+0.034}\ [-0.078, +0.146]$ \\
    $q_{t-1}$ (previous query) & $\mathbf{+0.508}\ [+0.299, +0.725]$ & \textbf{24 / 32} & $-0.026\ [-0.099, +0.050]$ \\
    \bottomrule
  \end{tabular}
\end{table}

With an 8K replay, the previous query gives the largest mean benefit from earlier text.
The gap in mean loss between standard GDN and the previous-query model falls from 57.00 to 55.95 nats per 1,000 tokens after the reset.
Thus 98.2\% of the gap remains when both models see only the preceding 8K tokens before the targets.
With a 32K replay, only the previous key $k_{t-1}$ has an interval entirely above zero.

\subsection{Effective attention and distant writes}
\label{app:ablation_attention}

The structured state space duality behind Mamba-2 \citep{dao2024transformers} lets us express Forecast's readout as attention over prediction errors.
Because \emph{today's query is tomorrow's key}, each write subtracts the preceding readout.
This gives a closed form for how feedback changes the weight of each local residual.

\paragraph{Forecast as an attention readout.}
Fix the queries and gates of one head and stack the memory readouts $p_j-m_j$, prediction errors $e_j$, and local residuals $r_j$ as rows of $O$, $E$, and $R$.
Expanding Equation~\eqref{eq:update} from $S_0=0$ gives
\begin{equation}
  O=DE,\qquad
  D_{ji}=\beta_i\left(\prod_{\ell=i}^{j}\rho_\ell\right)a_j^\top a_{i-1}
  \quad (i\le j),\qquad D_{ji}=0\quad(i>j).
  \label{eq:direct_match}
\end{equation}
The direct match $D_{ji}$ combines address similarity, gain, and retention.
With independent keys, the estimate at the write address can differ from the preceding readout.
Reusing $a_{i-1}$ gives $E=R-JO$, where $J$ shifts rows down by one and inserts a zero first row.
The effective attention matrix $C$ follows by substitution,
\begin{equation}
  O=D(R-JO)=CR,\qquad C=(I+DJ)^{-1}D.
  \label{eq:effective_attention}
\end{equation}
Since $DJ$ is strictly lower triangular, $D$ alone determines the signed weights in Equation~\eqref{eq:expansion}.
For example, $c_{i+1,i}=D_{i+1,i}-D_{i+1,i+1}D_{ii}$ accounts for the part of $r_i$ already read at $i$.

Direct maps omit the subtraction at each write, keeping addresses and gates fixed.
We compare weights on $r_i$ in Forecast and $v_i$ in both baselines.
For cumulative log decay $s$, the GDN-2 evaluation kernel uses $e^s$ within 64-token chunks and $e^{s/\ln 2}$ for cross-chunk state propagation and readout.
We use the full gate $w_i$ for reconstruction and report signed RMS coefficients across value channels.
Pooled relative $\ell_2$ error is below $0.5\%$ for each model on 16 PG-19 passages.

\begin{figure}[ht]
  \centering
  \includegraphics[width=.86\textwidth]{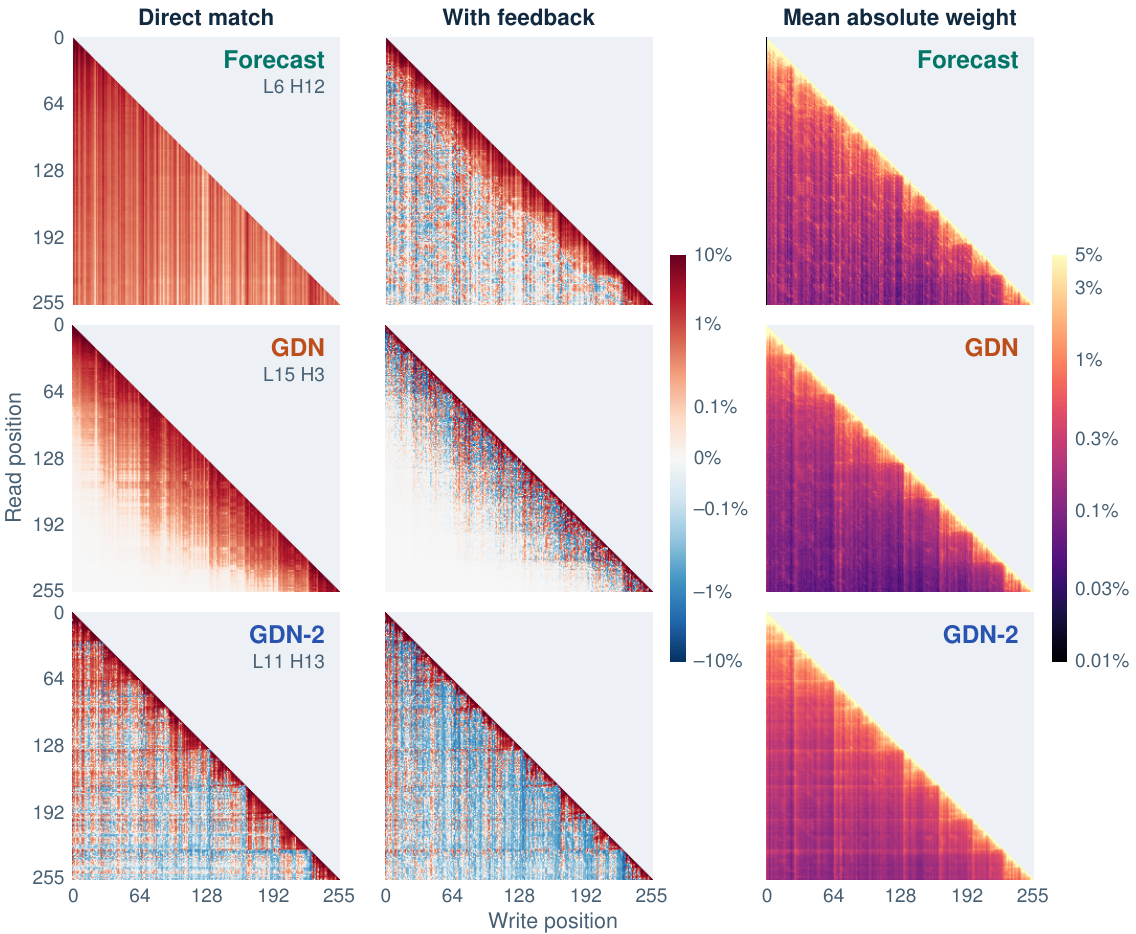}
  \caption{Readout weights on the same 256 PG-19 tokens. We normalize each nonzero row by its $\ell_1$ norm. The right column averages absolute weights after feedback over all layers and heads. The first two columns show signed weights before and after feedback for the head whose absolute effective weights are closest to this mean in $\ell_1$ distance.}
  \label{fig:effective_attention}
\end{figure}

\paragraph{How feedback concentrates the readout.}
Vertical stripes in the left column of Figure~\ref{fig:effective_attention} mark writes that match many later queries.
In the middle column, feedback breaks Forecast's stripes into a more selective pattern of positive (red) and negative (blue) weights.
For normalized absolute weights $u_i$ in a row, the effective number of writes is $1/\sum_i u_i^2$.
Feedback lowers this count in every model on all 16 books. In Forecast, the mean over heads and all but the first query falls from 29.0 to 17.7.

\paragraph{Which heads use distant context?}
In the lower left of the mean maps, Forecast and GDN-2 give more weight to early writes than GDN.
We rank heads by their share of absolute effective weight beyond 8K over the last 128 queries of eight 16K passages.
On 32 other books, we reset the top 10\% of heads at token 15,872 and replay their last 8K scan inputs.
Loss on the next 512 targets rises more than for random heads in all three models (Table~\ref{tab:attention_heads}).
The increase for selected heads is 7.51 nats per 1,000 targets larger in Forecast than in GDN-2 (paired 95\% interval $[3.09,12.33]$).

\begin{table}[ht]
  \centering
  \caption{Mean weight beyond 8K and excess loss after removing early writes. Higher excess loss indicates greater reliance on those writes. We average four random sets matched by layer. Intervals use a paired 95\% bootstrap over 32 books.}
  \label{tab:attention_heads}
  \papertablestyle[4.5pt]
  \begin{tabular}{lrrrrrrr}
    \toprule
    & & \multicolumn{2}{c}{Weight beyond 8K $\uparrow$} & \multicolumn{4}{c}{Excess loss (nats per 1,000 targets) $\uparrow$} \\
    \cmidrule(lr){3-4}\cmidrule(lr){5-8}
    Model & Heads selected & Direct & Effective & All heads & Selected & Random & Selected $-$ random \\
    \midrule
    Forecast & 38 / 384 & \textbf{9.04\%} & \textbf{4.15\%} & \textbf{12.27} & \textbf{9.90} & \textbf{2.22} & $\mathbf{7.68}\ [4.93,11.43]$ \\
    GDN & 14 / 144 & 3.03\% & 1.37\% & \underline{5.60} & \underline{5.27} & \underline{0.94} & $\underline{4.32}\ [2.90,5.84]$ \\
    GDN-2 & 29 / 288 & \underline{6.68\%} & \underline{2.76\%} & 2.67 & 2.39 & 0.03 & $2.36\ [0.22,4.69]$ \\
    \bottomrule
  \end{tabular}
\end{table}

\end{document}